%% file: main.tex
\documentclass[10pt, conference, letterpaper]{IEEEtran} 

\AtBeginDocument{%
  \providecommand\BibTeX{{%
    \normalfont B\kern-0.5em{\scshape i\kern-0.25em b}\kern-0.8em\TeX}}}
    
\usepackage[T1]{fontenc}
\usepackage{graphicx}
\usepackage{float}
\graphicspath{ {images/} }
\usepackage{dsfont}
\usepackage{amsmath}
 
\usepackage[ruled,vlined]{algorithm2e}
\usepackage{amsthm}

\usepackage[font=small]{caption}
\usepackage{subcaption}
\usepackage[export]{adjustbox}
\usepackage{siunitx}
\usepackage{colortbl}
\usepackage{algorithmic}
\usepackage[thinlines]{easytable}
\usepackage{siunitx}
\usepackage[normalem]{ulem}
\usepackage{amsfonts}
\usepackage{multirow,verbatim}
\usepackage[normalem]{ulem}
\usepackage[dvipsnames]{xcolor}
\usepackage{url}
\usepackage{tikz}
\usetikzlibrary{tikzmark}
\usepackage{multirow}
\usepackage{amsthm}
\usepackage[english]{babel}

\usepackage{booktabs,makecell,multirow,hhline,threeparttable} 
\usepackage{xcolor,colortbl,pgf}
\definecolor{Color1}{RGB}{240, 240, 240}
\usepackage{makecell}
\usepackage[top=0.7in, bottom=1.0in, left=0.7in, right=0.7in]{geometry}
\usepackage{hyperref}
\usepackage{orcidlink}

\definecolor{lightgray}{RGB}{211,211,211}
\definecolor{LightCyan}{RGB}{224,255,255}

\SetKwComment{Comment}{$\triangleright$\ }{}

\newcolumntype{b}{>{\columncolor{blue!10}}c}
\newcolumntype{y}{>{\columncolor{yellow!10}}c}
\newcolumntype{d}{>{\columncolor{red!7}}c}

\SetKwInput{KwInput}{Input}                
\SetKwInput{KwOutput}{Output}              

\input{tools/math_symbols}

\begin{document}

\title{RF-SENSE: Passive RF Sensing for Dismount Localization in Occluded Environments}

\author{
		\IEEEauthorblockN{
        Shafi Ullah Khan \IEEEauthorrefmark{1}, Madan Baduwal\IEEEauthorrefmark{2}, Vini Chaudhary,\IEEEauthorrefmark{2}, and
        Debashri Roy\IEEEauthorrefmark{1}
        }

\IEEEauthorblockA{
        \small
\IEEEauthorrefmark{1}The University of Texas at Arlington, USA, \IEEEauthorrefmark{2} Mississippi State University \\
Emails: \footnotesize{\texttt{shafiullah.khan@uta.edu;mb4239@msstate.edu; vchaudhary@cse.msstate.edu; debashri.roy@uta.edu}}
\vspace{-15pt}
}
}

\maketitle

\begin{abstract}
Sensing supports situational awareness by revealing the location and movement of personnel in mission-critical defense and security operations. Electro-optical and infrared sensors provide detailed observations, but vegetation, structures, and canopies can interrupt visual tracking. Transmissions carried by dismounts offer a complementary radio-frequency (RF) sensing opportunity. Conventional time-difference-of-arrival (TDoA) localization uses delays measured across passive receivers, yet multipath, timing errors, and ambiguous correlation peaks can degrade its position estimates. We propose a causal multitask Transformer that combines observations from three passive RF receivers and captures temporal dependencies in their spectral features. A shared encoder supports two tasks: inferring dismount motion state and directly estimating ground-plane position. Evaluation on the ESCAPE II multiple-dismount data yields 94.14\% balanced accuracy for motion inference and median localization errors of 0.74, 0.38, 4.88, and 3.58 m for dismounts 1, 2, 3, and 5, respectively. We compare localization against a quality-gated TDoA baseline and project RF estimates into camera frames for diagnostic visualization.
\end{abstract}


\input{Sections/1-introduction}
\vspace*{-5pt}
\input{Sections/related}
\vspace*{-5pt}
\input{Sections/3-proposed_framework}
\vspace*{-5pt}
\input{Sections/4-experiments}
\vspace*{-5pt}
\input{Sections/6-conclusion}
\vspace*{-5pt}

\section*{Acknowledgment}

\label{sec:ack}
This work is funded by the Air Force Defense Research Sciences Program grant number FA9550261B315. Any opinions, findings and conclusions or recommendations expressed in this material are those of the authors and do not necessarily reflect the views of the U.S. Government.


\bibliographystyle{IEEEtran} 
\bibliography{reference}

\end{document}

%% file: tools/math_symbols.tex
{}

\usepackage{amsmath,amsfonts,bm}

\def\eqref#1{equation~\ref{#1}}

\def\1{\bm{1}}

\DeclareMathAlphabet{\mathsfit}{\encodingdefault}{\sfdefault}{m}{sl}
\SetMathAlphabet{\mathsfit}{bold}{\encodingdefault}{\sfdefault}{bx}{n}



%% file: Sections/1-introduction.tex
\vspace{-5pt}
\section{Introduction}
\label{sec:introduction}
\vspace{-2pt}

\noindent\textbf{Sensing Applications in Situational Awareness.}
In defense and security operations, situational awareness is
essential for understanding the operational environment and
supporting timely decisions. Surveillance systems must observe
dynamic scenes in which personnel move through terrain,
vegetation, buildings, and other structures. Maintaining a
consistent picture of these activities becomes difficult when
objects or terrain obstruct sensor observations, creating gaps
in the information available to operators
\cite{zulch2019escape,escapeii2023overview}. The convergence of communication and sensing provides an opportunity
to strengthen this awareness using signals and infrastructure that
already exist for wireless communication. Integrated sensing and
communications (ISAC) seeks to extract information about targets and
their motion while maintaining communication functionality, reducing
the dependence on separate sensing systems and supporting more
distributed and operationally efficient deployments
\cite{zhang2022practical,demir2024iscout}.
This capability is
particularly relevant to defense applications, where sensing must
remain available across complex environments and under changing
observation conditions.
Electro-optical and infrared sensors provide detailed observations when
personnel are visible within their field of view. However, buildings,
vegetation, and other obstructions can interrupt detection even when a
person remains inside the monitored area
\cite{escapeii2023overview}. These interruptions are particularly
challenging in multi-dismount scenarios, where associating a person
who reappears with an earlier observation may become ambiguous.
Radio-frequency (RF) sensing offers a complementary opportunity: when
a dismount carries a transmitting device, its communication signal can
be observed by spatially separated receivers and used to estimate the
emitter's position and motion without requiring continuous visual
observation
\cite{daponte2018compressed,pu2013wisee,qian2017widar}.

\noindent\textbf{RF Localization Challenges.}
Estimating an emitter's position from RF measurements is also challenging in
complex propagation environments. Geometric time-difference-of-arrival
(TDoA) methods estimate relative signal delays between receiver pairs
and use those delays to determine the emitter's location
\cite{wang2025drone,li2025parafac}. Their
performance depends on identifying reliable correlation peaks, which
can be affected by multipath, interference, limited signal bandwidth,
and receiver timing errors \cite{huang2023robust,ling2026error}. For
example, at a sampling rate of $25$ MS/s, adjacent samples are
separated by $40$ ns, corresponding to approximately $12$ m of
propagation-path difference. Subsample interpolation can refine the delay
estimate, while the achievable position accuracy also depends on signal
bandwidth, measurement quality, and receiver geometry \cite{li2025parafac}. These
challenges motivate the investigation of temporal RF observations for dismount
motion classification and localization.

\noindent\textbf{Novel Contributions.} In this work, we propose a Transformer-based passive-RF sensing
framework that uses temporal dependencies in received signals to
classify the motion state and estimate the ground-plane position of
transmitter-equipped dismounts \cite{schwarz2025transformer}. We evaluate the
framework using the real-world ESCAPE II multi-dismount dataset, which was designed to
support detection and tracking research in scenarios containing
occlusions \cite{escapeii2023overview}. GPS provides supervision and
evaluation references, while geometric TDoA serves as a localization
baseline. We also project estimated positions into camera frames for
diagnostic visual interpretation.

The main contributions of this paper are as follows:

\begin{enumerate}
    \item[\textit{C1.}] We develop a Transformer-based RF sensing approach
    to infer dismount motion and compare its performance with alternative
    methods.

    \item[\textit{C2.}] We develop an RF-only localization approach for
    dismounts in a multi-dismount scenario containing visual occlusions.
    We evaluate the estimated positions against GPS references for D1,
    D2, D3, and D5, and examine geometric TDoA as a baseline.

    \item[\textit{C3.}] We develop a timing-aware ground-to-image projection
    that maps RF-estimated positions into camera frames for diagnostic
    comparison with GPS and TDoA estimates.
\end{enumerate}

%% file: Sections/related.tex
\section{Related Work}
\label{sec:related_work}

RF sensing has been used to infer human activity, target motion, and
location from wireless measurements. Zhu et al.\ proposed RF-AcSense for
activity recognition and localization using a passive RFID tag array
\cite{zhu2024rfacsense}. Su et al.\ developed TomoID, which uses RFID
received-signal strength, phase, and read-rate measurements with a
machine-learning pipeline for multi-user localization
\cite{su2023tomoID}. Demir et al.\ repurposed 5G positioning reference
signals for target sensing and estimated target range and velocity from
communication waveforms \cite{demir2024iscout}. Wewelwala et al.\
combined passive-RF localization with electro-optical detections for
small-drone tracking \cite{wewelwala2024fusion}. These studies
demonstrate the value of communication-related RF measurements for
sensing, but they rely on RFID-derived measurements, reflected 5G
reference signals, or optical detections for target association.

Emitter localization has also been studied using geometric measurements
from multiple receivers. Wang et al.\ analyzed TDoA-based drone-controller
localization under multipath and receiver synchronization errors
\cite{wang2025drone}. Li et al.\ developed TDoA estimation and
direct-positioning methods using cross-correlation measurements
\cite{li2025parafac}. Ling et al.\ introduced error-based filtering and
adaptive weighting for downlink TDoA localization under non-line-of-sight
conditions \cite{ling2026error}. A central challenge for these methods is
obtaining reliable relative-delay estimates: ambiguous correlation peaks,
timing errors, and multipath can produce inconsistent geometric
constraints. Filtering and weighting can reduce the influence of erroneous
measurements, but depend on identifying or characterizing those errors.

\noindent\textbf{Innovative Opportunity.}
Existing RF sensing approaches often rely on explicit geometric
constraints, reliable delay peaks, or short-window descriptors with
limited temporal context. These assumptions become fragile under
multipath, interference, receiver-dependent effects, and temporal
variability. We therefore propose a causal Transformer that learns a
time-varying spatial signature from ordered multi-receiver observations
and combines information across time and receivers for stable position
estimation.

%% file: Sections/3-proposed_framework.tex
\section{Problem Formulation and Solution}
\label{sec:problem_formulation}









\subsubsection{Dismount Motion-State Inference}
\label{sec:motion_problem}

We formulate motion-state inference as a binary classification problem for
the four transmitter-equipped dismounts
$d\in\{1,2,3,5\}$. The GPS position of dismount $d$ at time $t$ is
represented in local East--North coordinates as
$\mathbf{p}^{\mathrm{GPS}}_d(t)=[e_d(t),n_d(t)]^{\mathsf T}$.
Dismount D4 is excluded because it does not carry an RF transmitter.

For each RF epoch $t_k$, the displacement over a centered one-second
interval is computed as

\begin{equation}
\Delta p_{d,k}
=
\left\|
\mathbf{p}^{\mathrm{GPS}}_d(t_k+0.5)
-
\mathbf{p}^{\mathrm{GPS}}_d(t_k-0.5)
\right\|_2,
\label{eq:motion_displacement}
\end{equation}

where the GPS positions are obtained by temporal interpolation of the
recorded trajectory. The corresponding reference state is defined as

\begin{equation}
y_{d,k}
=
\begin{cases}
0, & \Delta p_{d,k}\leq 0.5~\mathrm{m},\\
1, & \Delta p_{d,k}>0.5~\mathrm{m},
\end{cases}
\label{eq:motion_label}
\end{equation}

where $0$ and $1$ denote static and moving states, respectively. Given
the causal RF observations $\mathbf{X}_{d,k}$ from
$\{\mathrm{D}_{101},\mathrm{D}_{102},\mathrm{D}_{103}\}$, the motion
estimate is represented as
$\hat{y}_{d,k}=\mathcal{C}_{\theta}(\mathbf{X}_{d,k})\in\{0,1\}$.
GPS is used only to construct the reference labels and is not included
in $\mathbf{X}_{d,k}$.









\subsubsection{RF-Based Dismount Localization}
\label{sec:localization_problem}

We formulate RF-based localization as a two-dimensional regression problem
for the transmitter-equipped dismounts
$d\in\{1,2,3,5\}$. At observation time $t_k$, the GPS reference
position is represented by the East--North vector
$\mathbf{p}_{d,k}=[e_{d,k},n_{d,k}]^{\mathsf T}\in\mathbb{R}^{2}$,
where the coordinates are expressed in meters.

Given the causal RF observations
$\mathbf{X}_{d,k}$ from
$\{\mathrm{D}_{101},\mathrm{D}_{102},\mathrm{D}_{103}\}$, the estimated
position is represented as
$\hat{\mathbf{p}}_{d,k}
=\mathcal{R}_{\theta}(\mathbf{X}_{d,k})
=[\hat{e}_{d,k},\hat{n}_{d,k}]^{\mathsf T}$.
The localization error is measured using the Euclidean distance

\begin{equation}
\epsilon_{d,k}
=
\left\|
\hat{\mathbf{p}}_{d,k}
-
\mathbf{p}_{d,k}
\right\|_2 .
\label{eq:localization_error}
\end{equation}

\subsubsection{Ground-to-Image Projection}
\label{sec:projection_problem}

The ground-to-image mapping is represented by a planar homography. The
acquisition time of video frame $f$ is

\begin{equation}
t_f=t_{\mathrm{trigger}}+\frac{f}{f_{\mathrm{cam}}},
\label{eq:frame_time}
\end{equation}

where $f_{\mathrm{cam}}=30$ frames/s. The documented $18$-s GPS timing
correction is applied once before interpolating each dismount trajectory
at $t_f$.

The identities of dismounts $\mathrm{D}_1$, $\mathrm{D}_2$, $\mathrm{D}_3$,
and $\mathrm{D}_5$ are used to associate each GPS position
$\mathbf{p}_{d,f}=[e_{d,f},n_{d,f},1]^{\mathsf T}$ with the corresponding
annotated image foot point
$\mathbf{q}_{d,f}=[u_{d,f},v_{d,f},1]^{\mathsf T}$. Static background
features register each video frame to a common reference frame. These
GPS--image correspondences are used to estimate

\begin{equation}
\mathbf{q}^{\,0}_{d,f}
\sim
\mathbf{H}_{g\rightarrow0}\mathbf{p}_{d,f},
\label{eq:ground_homography}
\end{equation}

where $\mathbf{H}_{g\rightarrow0}\in\mathbb{R}^{3\times3}$ is estimated
using RANSAC. No artificial ground grid or manually defined pixel-to-meter
grid is used; calibration is obtained directly from GPS positions and
identity-matched image correspondences.

For a ground-plane estimate
$\hat{\mathbf{p}}=[\hat e,\hat n,1]^{\mathsf T}$, the corresponding
location in frame $f$ is obtained as

\begin{equation}
\hat{\mathbf{q}}^{\,f}
\sim
\mathbf{A}_{f\rightarrow0}^{-1}
\mathbf{H}_{g\rightarrow0}
\hat{\mathbf{p}},
\label{eq:ground_to_current_frame}
\end{equation}

where $\mathbf{A}_{f\rightarrow0}$ registers the current video frame
with the reference frame.

%% file: Sections/4-experiments.tex
\section{Experiments and Results}
\label{sec:experiments}

\subsection{Dataset and Scenario}
\label{subsec:data}

\begin{figure} [h]
    \centering
    \includegraphics[width=0.96\columnwidth]{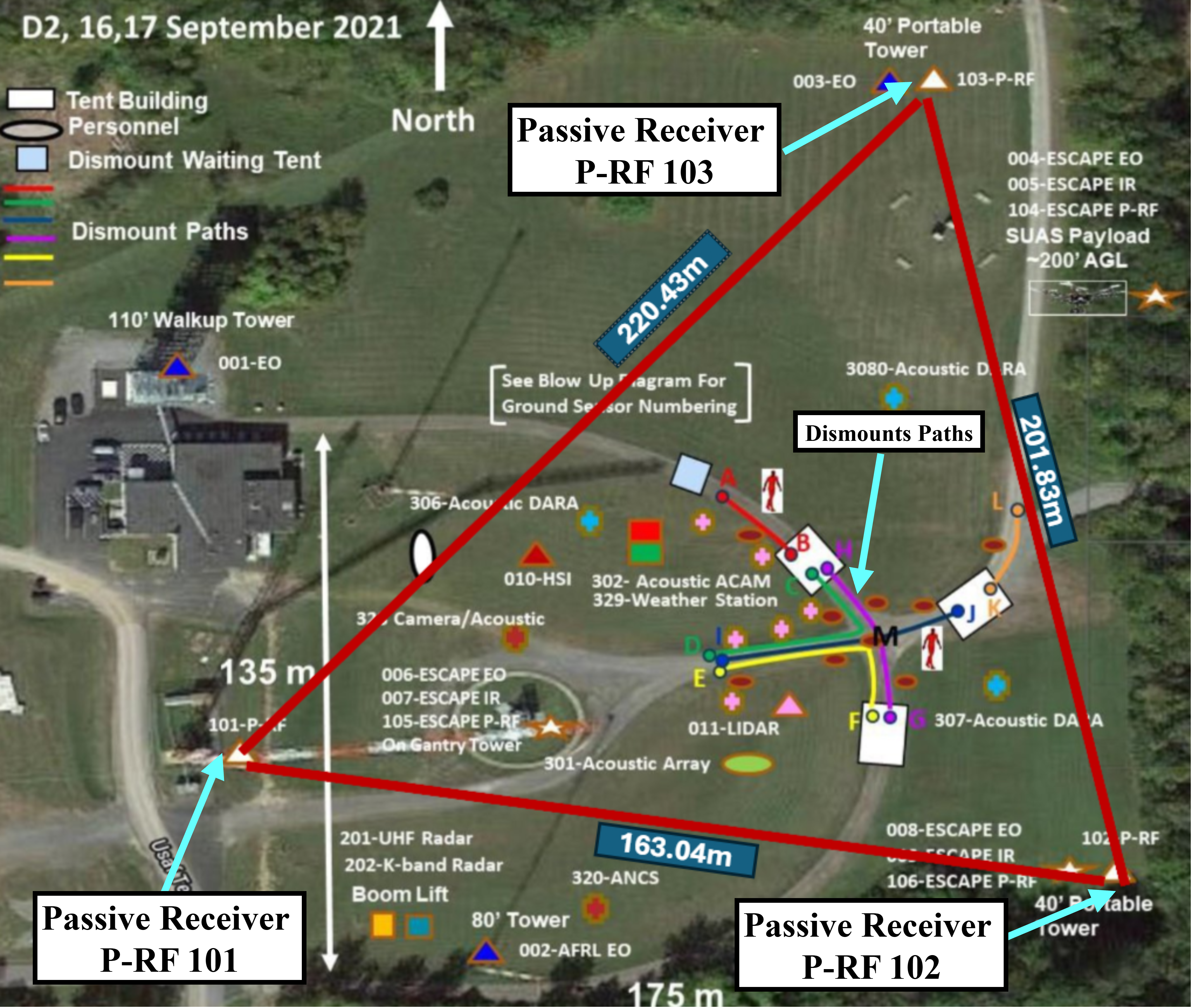}
    \caption{ESCAPE II multiple-dismount field layout showing the
    prescribed routes, canopies, and distributed sensor locations.}
    \label{fig:d2_field}
\end{figure}

We use the ESCAPE II dataset, a distributed multisensor collection
designed for detection and tracking of personnel in operationally
relevant environments~\cite{zulch2019escape,escapeii2023overview}. Our
study considers the multiple-dismount scenario, in which five
participants follow prescribed routes through a field containing three
canopies that introduce temporary visual occlusions. The field layout,
walking routes, and sensor deployment are shown in
Fig.~\ref{fig:d2_field}.

\begin{figure*}[t]
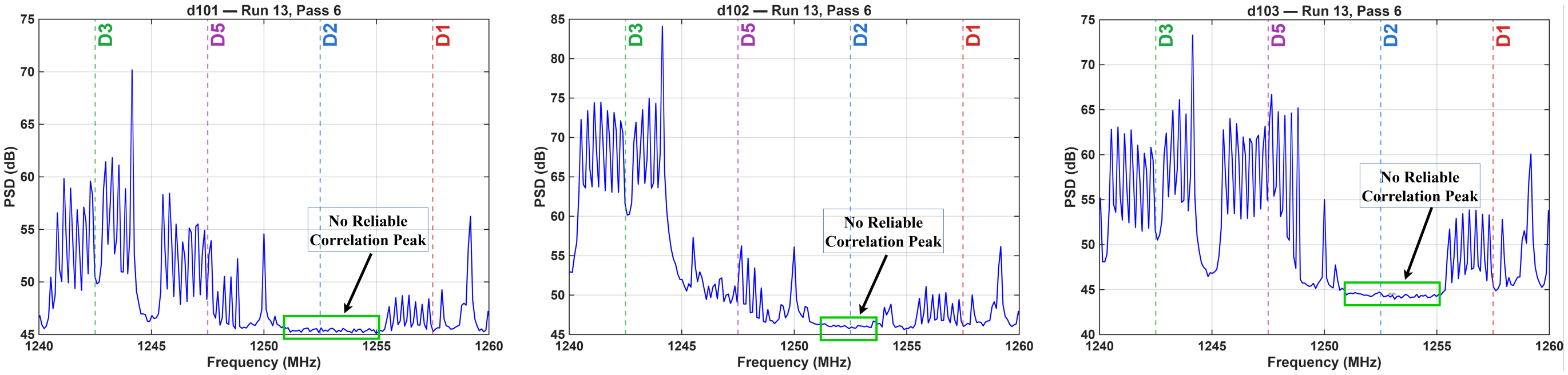

    \centering
    \begin{subfigure}{0.32\textwidth}
        \centering
        \includegraphics[width=\linewidth]{figures/d101_copy.png}
        \caption{$\mathrm{D}_{101}$}
    \end{subfigure}\hfill
    \begin{subfigure}{0.32\textwidth}
        \centering
        \includegraphics[width=\linewidth]{figures/d102_copy.png}
        \caption{$\mathrm{D}_{102}$}
    \end{subfigure}\hfill
    \begin{subfigure}{0.32\textwidth}
        \centering
        \includegraphics[width=\linewidth]{figures/d103_copy.png}
        \caption{$\mathrm{D}_{103}$}
    \end{subfigure}
    \caption{PSD measurements from $\mathrm{D}_{101}$--$\mathrm{D}_{103}$
    during Run 13, pass p06. Colored dashed lines mark the nominal
    transmitter frequencies. The green boxes highlight the weak and flat
    D2 band, where cross-correlation did not produce reliable TDoA peaks.}
    \label{fig:receiver_psd}
\end{figure*}

Four dismounts carry RF transmitters and are included in this study:
D1, D2, D3, and D5. Their nominal center frequencies are $1257.5$,
$1252.5$, $1242.5$, and $1247.5$ MHz, respectively. The transmissions are
observed by three spatially separated passive RF receivers,
$\mathcal{R}=\{\mathrm{D}_{101},\mathrm{D}_{102},\mathrm{D}_{103}\}$.
Each receiver is tuned to $1250$ MHz and records complex IQ samples at
$25$ MS/s. The receiver clocks are GPS-disciplined, and the recordings
contain timestamps that enable alignment across
$\mathrm{D}_{101}$--$\mathrm{D}_{103}$. Individual GPS trajectories
provide motion and position references, while electro-optical video
provides the image data used for ground-to-image calibration.
Representative receiver-dependent power spectra are shown in
Fig.~\ref{fig:receiver_psd}.

\noindent\textbf{Selected Run and Pass.}The ESCAPE II collection contains multiple scenarios, runs, and passes
with different personnel movements and sensor configurations. We use the
multiple-dismount scenario and select Run 13, pass p06 for all
experiments. During this run, D1, D2, and D3 begin along route A--B,
while D5 begins along route L--K. D3 continues along H--M--G and D5
continues along J--M--I, with the routes meeting at M. Each dismount is
processed independently using the RF band associated with its
transmitter, while observations from all three passive receivers,
$\mathcal{R}=\{\mathrm{D}_{101},\mathrm{D}_{102},\mathrm{D}_{103}\}$,
are used as inputs.
The synchronized RF data are sampled at $10$ feature epochs per second.
To prevent temporally adjacent observations from appearing on opposite
sides of the evaluation, the recording is divided into consecutive
$5$-s blocks. Let

\begin{equation}
b_k=\left\lfloor\frac{t_k}{5}\right\rfloor,
\qquad
\phi_k=t_k-5b_k ,
\label{eq:temporal_blocks}
\end{equation}

where $b_k$ is the block index and $\phi_k$ is the time within the
block. Samples from even-indexed blocks are used for training, and
samples from odd-indexed blocks are used for testing. A $0.5$-s guard
interval is removed from both ends of every block:
\vspace{-5pt}
\begin{equation}
\begin{aligned}
\mathcal{I}_{\mathrm{train}}
&=
\left\{k:b_k\bmod 2=0,\;0.5\leq\phi_k\leq4.5\right\},\\
\mathcal{I}_{\mathrm{test}}
&=
\left\{k:b_k\bmod 2=1,\;0.5\leq\phi_k\leq4.5\right\}.
\end{aligned}
\label{eq:train_test_split}
\end{equation}

A separate model is trained for each transmitter-equipped dismount.
Feature normalization is estimated using only the corresponding
training partition, and the testing partition is not used for model
fitting or parameter selection.
\subsection{RF Measurement Processing and Feature Representation}

The complex I/Q measurements from
$\mathcal{R}=\{\mathrm{D}_{101},\mathrm{D}_{102},\mathrm{D}_{103}\}$
are converted into spectral RF descriptors. Each receiver signal is
partitioned into $16{,}384$-sample Hann-windowed FFT blocks, equivalent
to $0.655$~ms at $25$~MS/s. The resulting power spectra are averaged
over a causal $250$~ms trailing window and grouped into 16 transmitter-band
frequency intervals. This produces a 102-dimensional descriptor
$\mathbf{s}_k\in\mathbb{R}^{102}$ containing absolute PSD, spectral-shape,
signal-to-guard-band contrast, and receiver-relative power features.

At each 10-Hz epoch, the descriptor is augmented with its causal first
difference and causal standard deviation over the latest ten descriptors:

\vspace{-6pt}
\begin{equation}
\mathbf{x}_k=
\left[
\mathbf{s}_k,\;
\mathbf{s}_k-\mathbf{s}_{k-1},\;
\operatorname{Std}
\left(\mathbf{s}_{k-9:k}\right)
\right]
\in\mathbb{R}^{306}.
\label{eq:temporal_rf_features}
\end{equation}

The model input is a causal history of 20 feature vectors,
$\mathbf{X}_k=[\mathbf{x}_{k-19},\ldots,\mathbf{x}_k]
\in\mathbb{R}^{20\times306}$, representing approximately two seconds
of RF observations.  
\subsection{Multi-Task Transformer Architecture}
\label{subsec:transformer_architecture}

\begin{figure}[!h]
    \centering
    \includegraphics[width=0.65\columnwidth]{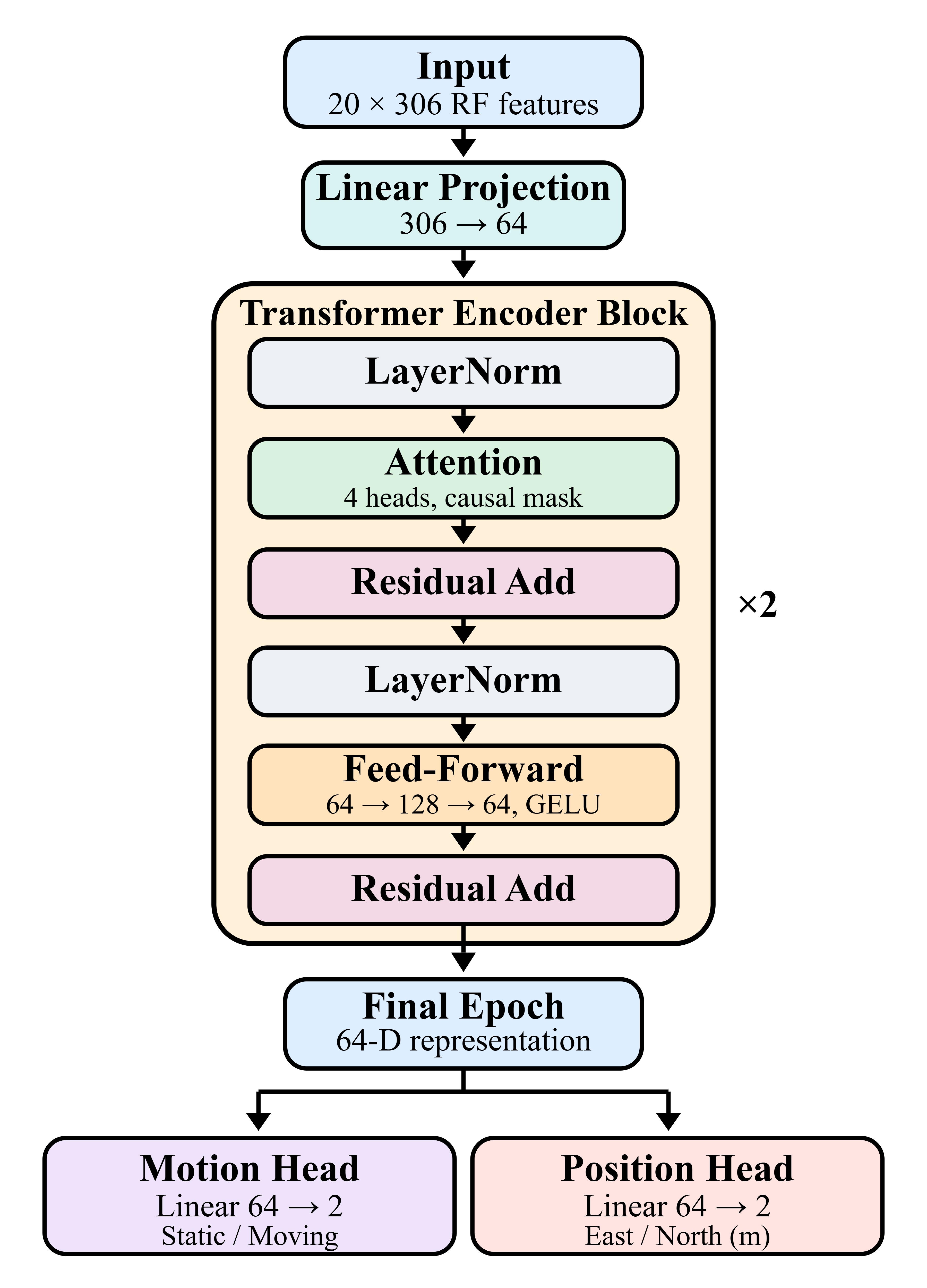}
    \caption{Architecture of the proposed multitask Transformer.}
    \label{fig:transformer_architecture}
\end{figure}

We use a causal multitask Transformer with an input sequence of
$20\times306$, corresponding to 20 temporal observations with 306 RF
features per observation. The complete model architecture is shown in
Fig.~\ref{fig:transformer_architecture}. A linear input layer projects
each 306-dimensional feature vector into a 64-dimensional embedding.
The encoder consists of two stacked Transformer layers. Each layer
contains four self-attention heads, a 128-dimensional feed-forward
network, GELU activation, and dropout of 0.1. An upper-triangular causal
mask prevents each observation from attending to future observations.
The 64-dimensional representation of the final sequence element is
shared by two task-specific linear heads. The motion head produces two
motion-state logits, while the localization head estimates the
East--North position:

\begin{equation}
\hat{\mathbf{p}}_k^{\mathrm{RF}}
=
\begin{bmatrix}
\hat{e}_k\\
\hat{n}_k
\end{bmatrix}.
\label{eq:rf_position_output}
\end{equation}

The joint training objective is

\begin{equation}
\mathcal{L}
=
\mathcal{L}_{\mathrm{CE}}
+
0.25\,\mathcal{L}_{\mathrm{SmoothL1}},
\label{eq:multitask_training_loss}
\end{equation}
where $\mathcal{L}_{\mathrm{CE}}$ is the class-weighted cross-entropy
loss for motion inference and $\mathcal{L}_{\mathrm{SmoothL1}}$ is the
East--North position regression loss.

\noindent\textbf{Implementation Details.}
The model was implemented in PyTorch and trained on an NVIDIA RTX 4090
GPU using the AdamW optimizer. We used a learning rate of $10^{-3}$,
weight decay of $10^{-4}$, a batch size of 32, and 150 training epochs.

\subsection{Evaluation Metrics}
\label{subsec:evaluation_metrics}

Motion inference is evaluated using static and moving recall, balanced
accuracy, and macro F1-score. Localization error is the Euclidean
distance, in meters, between the estimated and GPS positions and is
reported using median, P90, RMSE, and maximum error. Camera projection
error is the pixel distance between the projected position and the
reference ground-contact point, summarized by median, P90, and RMSE.

\subsection{Motion-State Classification Results}
\label{subsec:motion_results}

Table~\ref{tab:model_comparison_same_pass} compares the motion-state
performance of the evaluated models.
The Transformer achieves the highest balanced accuracy of 94.14\% and
static recall of 90.00\%, while maintaining a moving recall of 98.28\%
and a macro F1-score of 94.62\%. ExtraTrees obtains 93.57\% balanced
accuracy and 87.14\% static recall, although it provides the highest
macro F1-score of 95.80\%. CNN and GRU each achieve 89.29\% balanced
accuracy and 78.57\% static recall, while LSTM obtains 88.57\% and
77.14\%, respectively. Although these baselines achieve 100.00\%
moving recall, their lower static recall indicates that more static
observations are assigned to the moving state. The Transformer therefore
provides the strongest balance between the two motion conditions and
improves recognition of the more difficult static intervals.

\begin{table}[h!]
\centering
\caption{Motion-state classification using RF-only inputs.}
\label{tab:model_comparison_same_pass}
\begin{tabular}{lcccc}
\toprule
Model & Bal. Acc. & Static Rec. & Moving Rec. & Macro F1 \\
\midrule
ExtraTrees  & 93.57\% & 87.14\% & 100.00\% & 95.80\% \\
CNN         & 89.29\% & 78.57\% & 100.00\% & 92.74\% \\
GRU         & 89.29\% & 78.57\% & 100.00\% & 92.74\% \\
LSTM        & 88.57\% & 77.14\% & 100.00\% & 92.21\% \\
Transformer & \textbf{94.14\%} & \textbf{90.00\%} & 98.28\% & 94.62\% \\
\bottomrule
\end{tabular}
\end{table}
\noindent\textit{\textbf{Observation 1.}
The Transformer achieves the highest balanced accuracy (94.14\%) and
static recall (90\%), providing the most balanced motion-state
performance among the evaluated models. These results validate
\textbf{C1}.}

\subsection{RF Ground-Plane Localization}
\label{subsec:rf_localization_results}
\noindent\textbf{Numerical Results.}
Table~\ref{tab:dismount_localization} summarizes the ground-plane
localization results.  The Transformer achieves low errors
for all four transmitter-equipped dismounts. Its median errors are
$0.74$ m, $0.38$ m, $4.88$ m, and $3.58$ m for D1, D2, D3, and D5,
respectively. The corresponding RMSE values are $2.49$ m, $3.24$ m,
$7.97$ m, and $5.37$ m. These results show that the RF model can estimate
dismount position from passive receiver measurements across different
transmitters and trajectories.
Compared with the diagnostic TDoA baseline, the Transformer provides
substantially lower errors whenever a valid TDoA comparison is available.
For D1, the median error decreases from $29.96$ m for TDoA to $0.74$ m
for the Transformer, and the RMSE decreases from $30.91$ m to $2.49$ m.
For D3, the median error decreases from $26.21$ m to $4.88$ m. For D5,
the median error decreases from $29.70$ m to $3.58$ m. The Transformer
therefore provides a more stable position estimate than the
correlation-based geometric solution under the evaluated outdoor
propagation conditions.

\begin{table}[t]
\centering
\caption{Transformer and diagnostic TDoA localization errors for the
four transmitter-equipped dismounts. TDoA results are unavailable for
D2 because no reliable correlation peaks were observed}
\label{tab:dismount_localization}
\begin{tabular}{llccc}
\hline
Dismount & Method & Median (m) & P90 (m) & RMSE (m) \\
\hline
\multirow{2}{*}{D1}
& Transformer & 0.74 & 5.09 & 2.49 \\
& TDoA        & 29.96 & 37.68 & 30.91 \\
\hline
\multirow{2}{*}{D2}
& Transformer & 0.38 & 4.38 & 3.24 \\
& TDoA        & -- & -- & -- \\
\hline
\multirow{2}{*}{D3}
& Transformer & 4.88 & 15.11 & 7.97 \\
& TDoA        & 26.21 & 29.44 & 24.33 \\
\hline
\multirow{2}{*}{D5}
& Transformer & 3.58 & 8.71 & 5.37 \\
& TDoA        & 29.70 & 37.52 & 30.72 \\
\hline
\end{tabular}
\vspace{-10pt}
\end{table}

The D2 TDoA result is omitted from the table because the TDoA quality
gate rejected all evaluated D2 windows. TDoA localization requires a
reliable correlation peak for each receiver pair. The peak location is
used to estimate the relative propagation delay, and the resulting delays
must be mutually consistent with the three-receiver geometry. In the D2
recording, the relevant signal response is weak and comparatively flat
around the transmitter band. (See Fig.~\ref{fig:receiver_psd}.) The receiver-pair correlations consequently
do not produce stable, identifiable delay peaks. Without reliable delays,
the hyperbolic constraints cannot be formed consistently, so the
multilateration solution is not physically meaningful. The resulting
out-of-geometry estimate is therefore not interpreted as a valid
localization error.

In contrast, the Transformer does not require an explicit correlation
peak or the intersection of TDoA hyperbolas. It uses temporal and
receiver-dependent RF features to directly estimate the East--North
position. This distinction is particularly important for D2: although
the TDoA solution fails the quality gate, the Transformer achieves a
median error of $0.38$ m, a P90 error of $4.38$ m, and an RMSE of
$3.24$ m.

\begin{figure}[t]
    \centering

    \begin{subfigure}{0.24\textwidth}
        \centering
        \includegraphics[width=\linewidth]{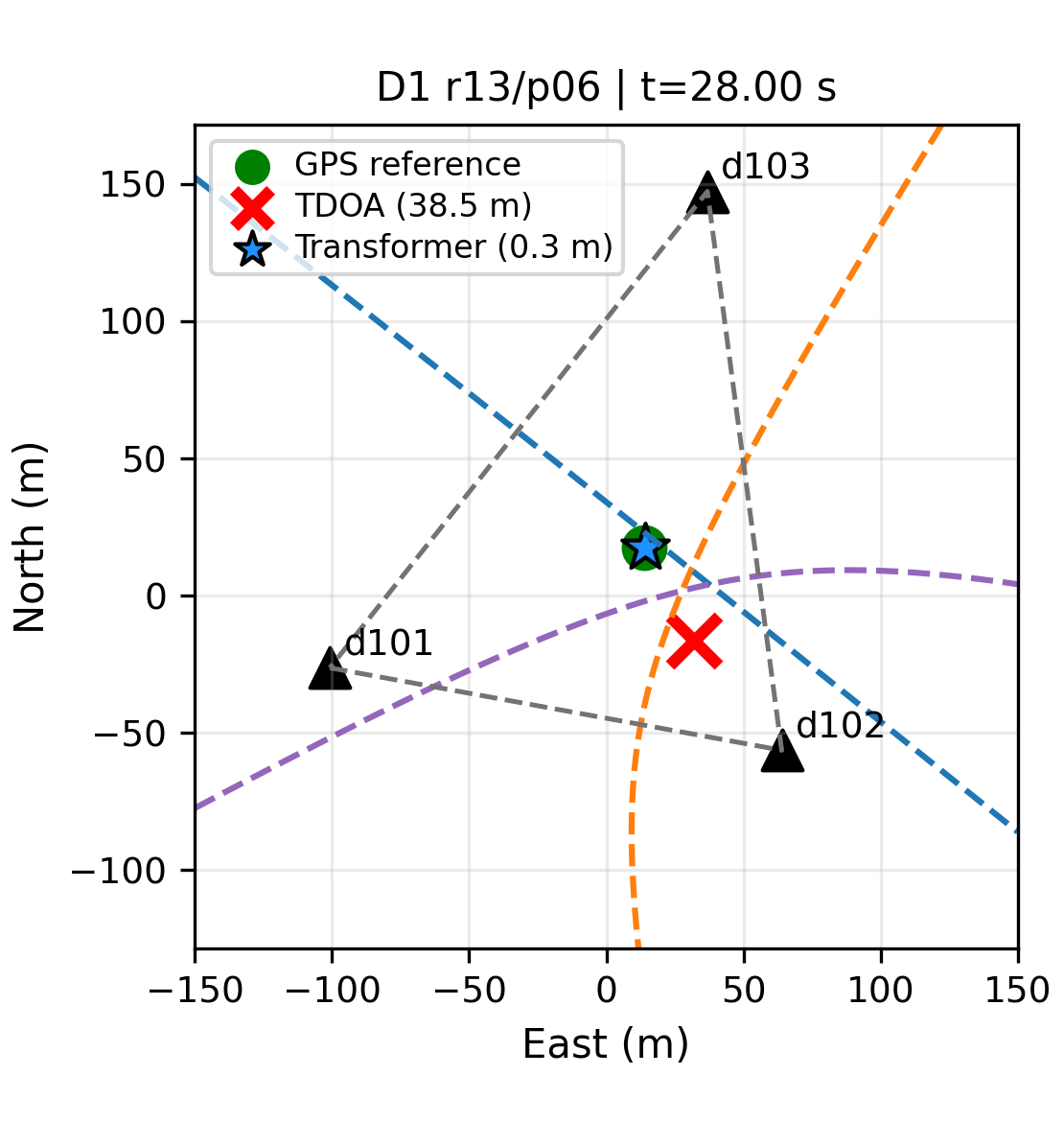}
        \caption{D1}
        \label{fig:geometry_d1}
    \end{subfigure}
    \hfill
    \begin{subfigure}{0.24\textwidth}
        \centering
        \includegraphics[width=\linewidth]{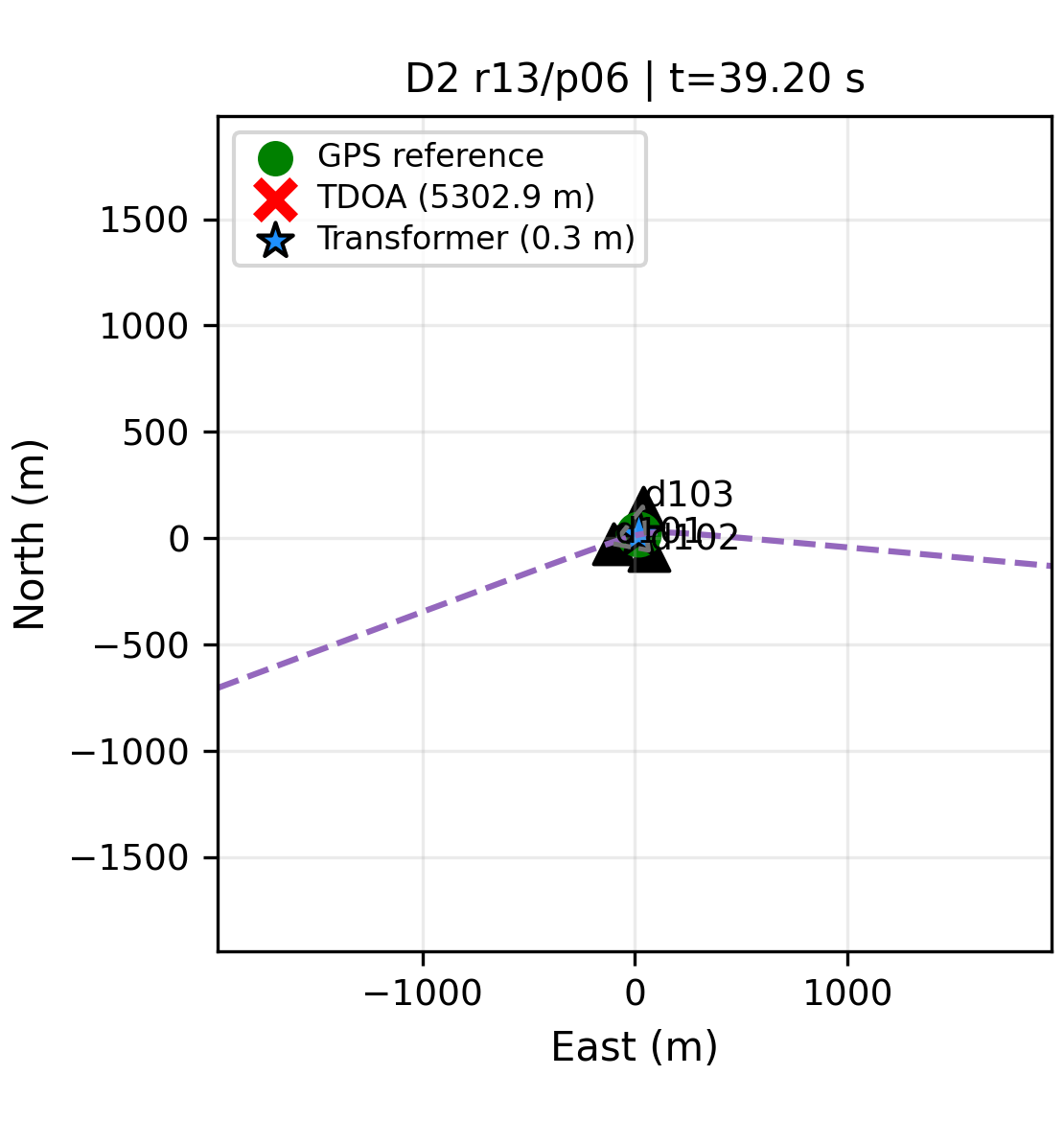}
        \caption{D2}
        \label{fig:geometry_d2}
    \end{subfigure}
    \hfill
    \begin{subfigure}{0.24\textwidth}
        \centering
        \includegraphics[width=\linewidth]{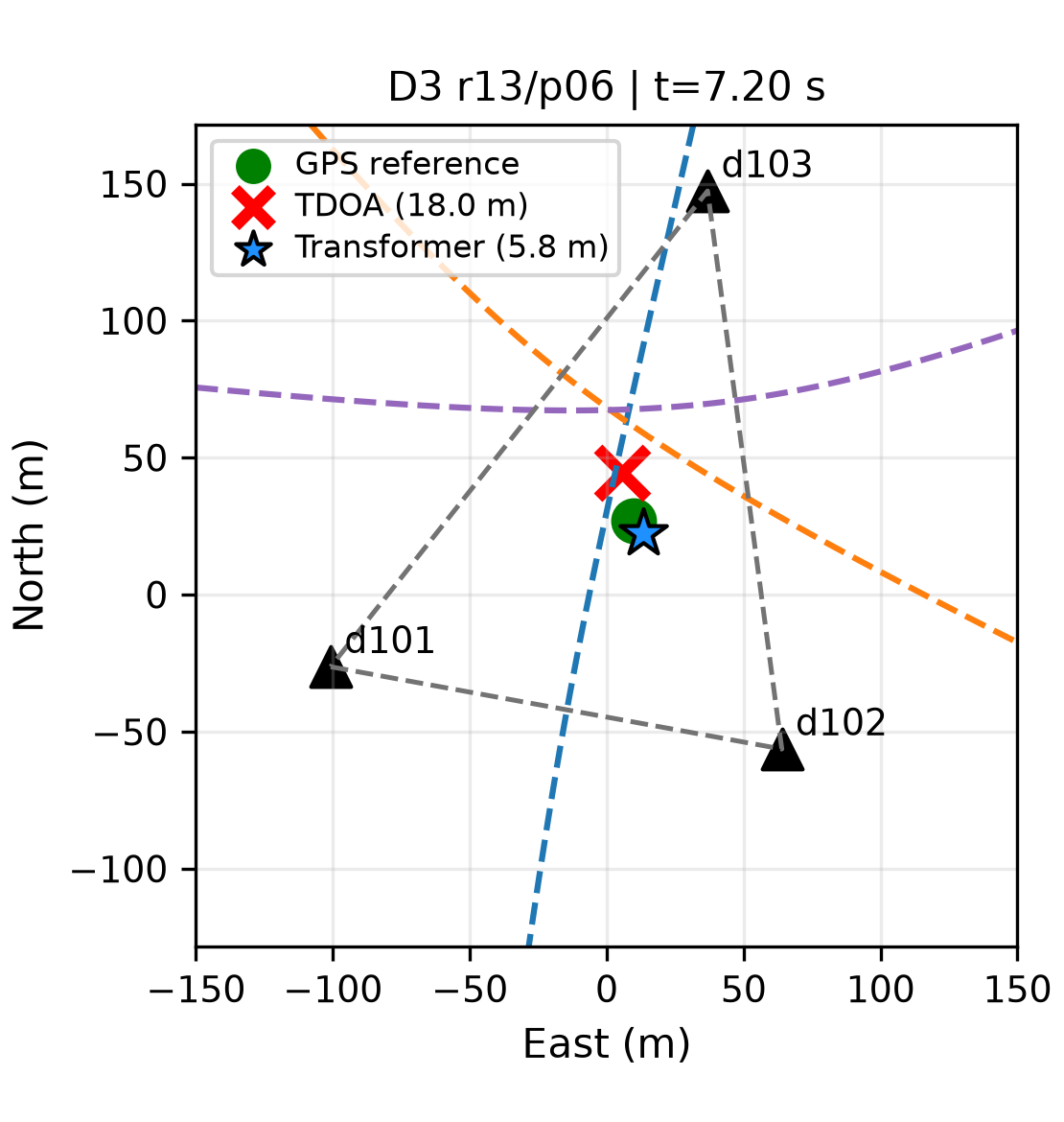}
        \caption{D3}
        \label{fig:geometry_d3}
    \end{subfigure}
    \hfill
    \begin{subfigure}{0.24\textwidth}
        \centering
        \includegraphics[width=\linewidth]{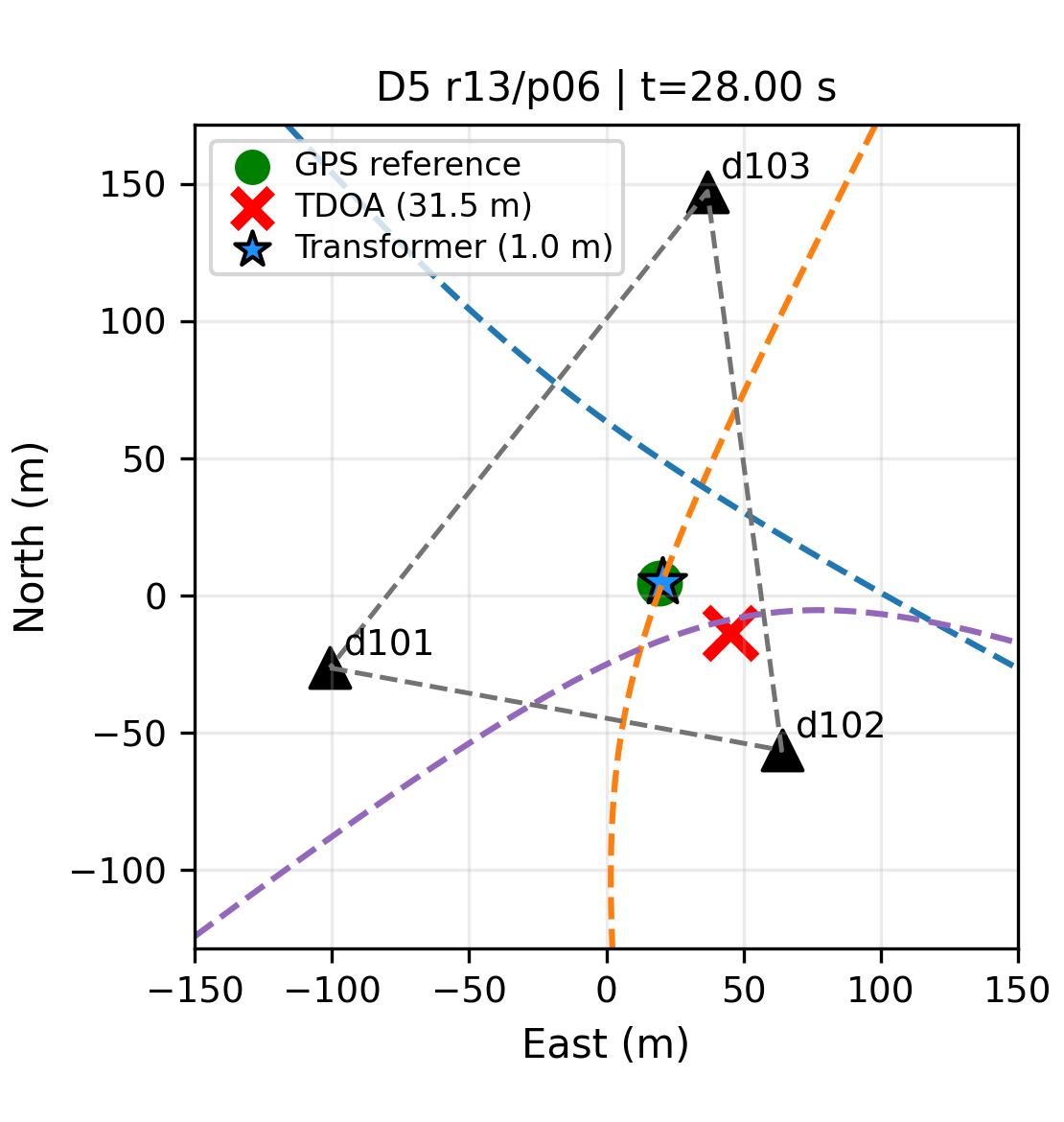}
        \caption{D5}
        \label{fig:geometry_d5}
    \end{subfigure}

    \caption{Representative RF localization results for D1, D2, D3, and D5.
    The green circle denotes the GPS reference, the red cross denotes the
    TDoA estimate, and the blue star denotes the our proposed model estimate.
    Receiver locations and corresponding TDoA hyperbolas are shown for each
    dismount.}
    \vspace{-10pt}
    \label{fig:rf_geometry_dismount_comparison}
\end{figure}

\noindent\textbf{Geometry-Based Results.}
Representative geometric comparisons are shown in
Fig.~\ref{fig:rf_geometry_dismount_comparison}. The plots show the
receiver locations, TDoA hyperbolic constraints, GPS reference, TDoA
estimate, and Transformer estimate. For the displayed examples, the
Transformer and TDoA errors are $0.3$ m and $38.5$ m for D1,
$0.3$ m and $5302.9$ m for D2, $5.8$ m and $18.0$ m for D3, and
$1.0$ m and $31.5$ m for D5, respectively. The D2 visualization is
included to show the failure mode of the geometric estimator: its
estimate lies far outside the local receiver geometry because the
underlying delay peaks are unreliable. The Transformer estimate remains
near the GPS reference. These examples are illustrative; the numerical
statistics in Table~\ref{tab:dismount_localization} summarize the
corresponding evaluations.

\noindent\textit{\textbf{Observation 2.}
The Transformer achieves lower localization errors than the diagnostic
TDoA baseline for D1, D3, and D5, while also producing a valid D2
estimate when the TDoA measurements fail because reliable correlation
peaks are not present. These results validate
\textbf{C2}.}

\subsection{RF-Based Camera Framing}
\label{subsec:camera_framing_results}

The calibrated ground-to-image model was used to evaluate whether
ground-plane RF localization can be represented consistently in the
camera coordinate system. Ground-plane estimates were projected into the
reference image and then registered to the corresponding video frames.
Ten selected D3 test epochs were processed, and all ten corresponding
video frames were successfully rendered. Independent image-foot
annotations were available for seven frames and were used to quantify
the pixel-level projection error. The resulting statistics are reported
in Table~\ref{tab:camera_projection_results}.

\begin{figure}[t]
    \centering

    \begin{subfigure}{0.49\textwidth}
        \centering
        \includegraphics[width=\linewidth]{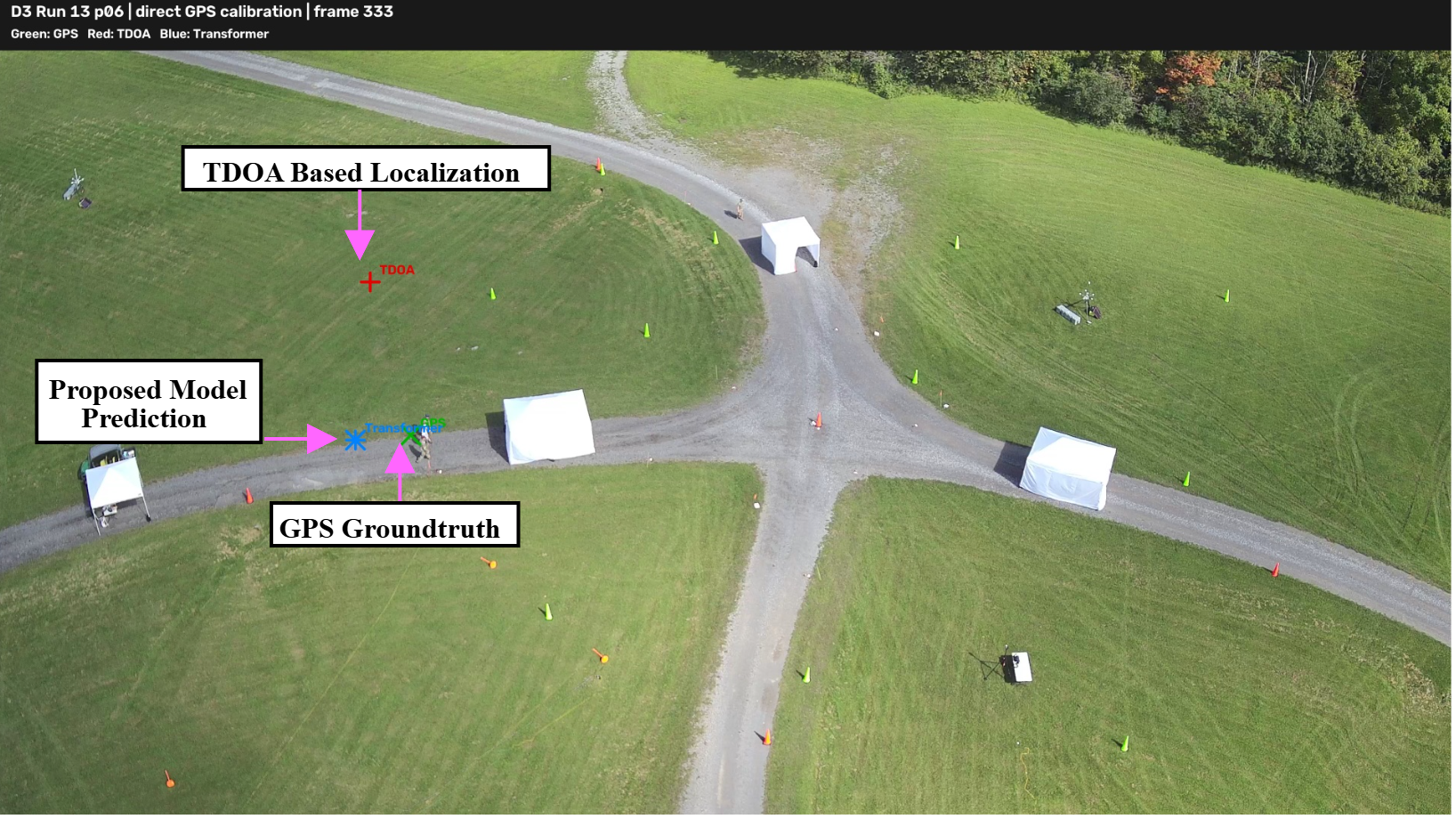}
        \caption{Example video frame}
        \label{fig:camera_frame_1245}
    \end{subfigure}
    \hfill
    \begin{subfigure}{0.49\textwidth}
        \centering
        \includegraphics[width=\linewidth]{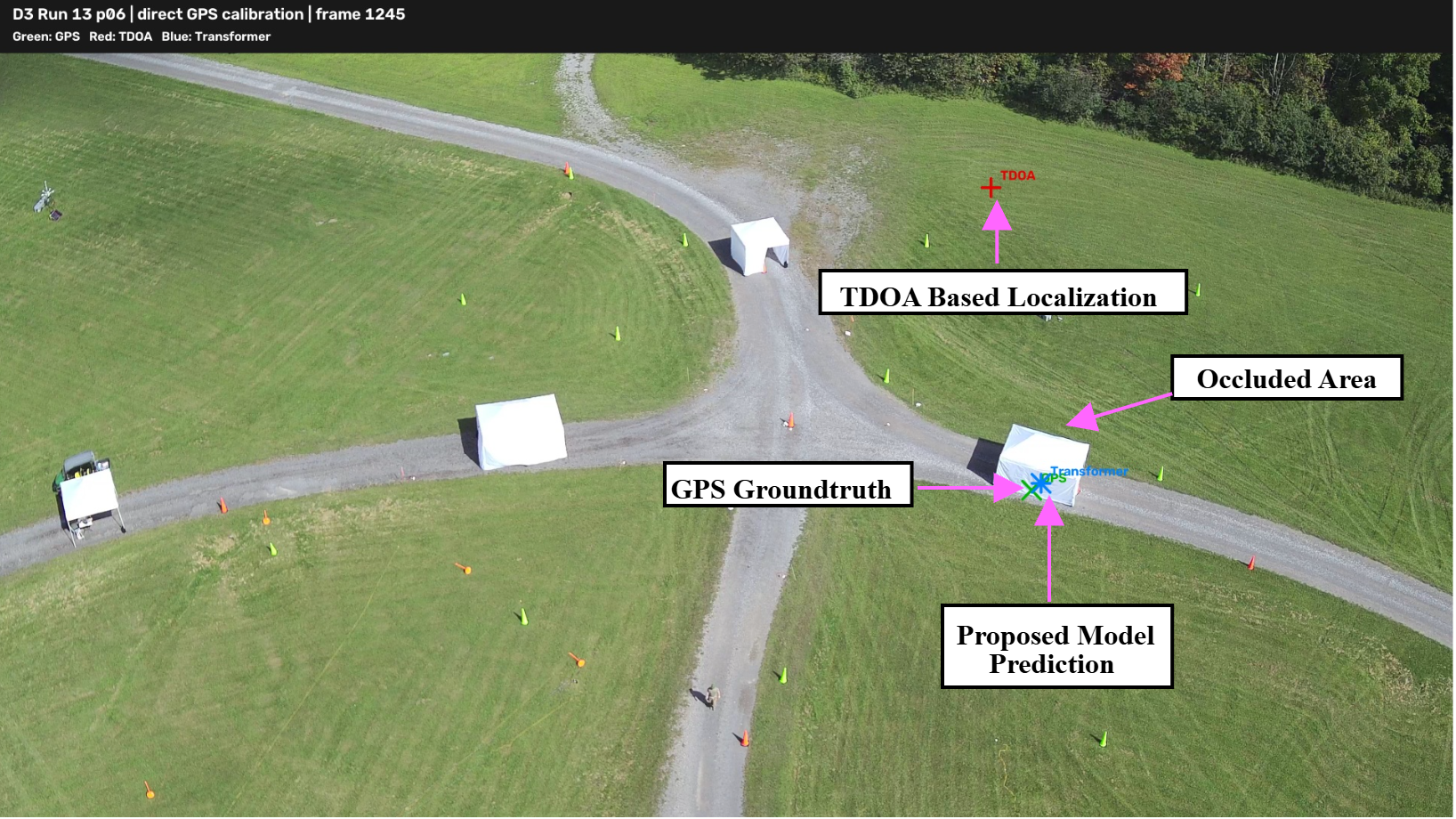}
        \caption{Occluded example}
        \label{fig:camera_frame_333}
    \end{subfigure}

    \caption{Camera-frame projection of the GPS, TDoA, and RF-based
    localization estimates. The green marker denotes the GPS reference,
    the red marker denotes the TDoA estimate, and the blue marker denotes
    the RF-based estimate. In (b), the dismount is inside a canopy and is
    not reliably visible to the optical camera, while the RF-based
    position remains available in the occluded region.}
    \vspace{-10pt}
    \label{fig:camera_framing_examples}
\end{figure}

\begin{table}[h]
\centering
\caption{Diagnostic camera-frame projection errors for selected test
epochs, measured in pixels relative to independent image-foot references.}
\label{tab:camera_projection_results}
\begin{tabular}{lccc}
\toprule
Method & Median (px) & P90 (px) & RMSE (px) \\
\midrule
Projected GPS        & 65.74  & 96.00   & 70.76  \\
Projected TDoA       & 443.36 & 1042.55 & 735.40 \\
Projected RF estimate & 251.75 & 554.77 & 414.35 \\
\bottomrule
\end{tabular}
\end{table}

The projected GPS error is nonzero because the measurement includes
uncertainty from GPS timing, image-foot annotation, frame registration,
and homography calibration. The projected RF error additionally reflects
the ground-plane localization error before projection. The RF-based
estimate achieves a median pixel error of $251.75$ pixels, compared with
$443.36$ pixels for the TDoA estimate. Its P90 error and RMSE are
$554.77$ and $414.35$ pixels, respectively, whereas TDoA produces
$1042.55$ pixels and $735.40$ pixels.

The qualitative results in Fig.~\ref{fig:camera_framing_examples}
illustrate the interpretation of these measurements. In
Fig.~\ref{fig:camera_frame_1245}, all projected estimates can be compared
with the visible scene. In Fig.~\ref{fig:camera_frame_333}, the dismount
is located within a canopy and is not reliably observable by the optical
camera. Nevertheless, the calibrated RF position projects to the
occluded region. This demonstrates that the camera frame provides a
geometric interpretation of the RF estimate, while localization remains
available when direct optical observation is interrupted.

\noindent\textit{\textbf{Observation 3.}}
\textit{The calibrated RF-to-camera mapping produces consistent
image-frame estimates and remains applicable in visually occluded
regions. The projected RF estimate reduces the median pixel error from
$443.36$ pixels for TDoA to $251.75$ pixels. These results validate
\textbf{C3}.}





%% file: Sections/6-conclusion.tex
\section{Conclusion}
\label{sec:conclusion}

This paper presents a passive-RF sensing framework for maintaining target
awareness when optical observation is interrupted. Specifically,
communication signals received by three spatially separated passive
receivers are converted into temporal RF descriptors, which a causal
multitask Transformer uses to infer motion state and estimate ground-plane
position without GPS, TDoA, or optical inputs during inference. The framework achieves 94.14\% balanced accuracy, with 90.00\%
static recall and 98.28\% moving recall, while obtaining median
localization errors of 0.74, 0.38, 4.88, and 3.58~m for D1, D2, D3, and
D5, respectively. Moreover, the calibrated RF-to-camera mapping provides
a geometric interpretation in visually occluded regions, reducing the
median pixel error from 443.36 pixels for TDoA to 251.75 pixels.

Future work will evaluate additional scenarios and runs, quantify
performance specifically during occlusion, and improve the independent
validation and accuracy of the RF-to-camera projection.